\documentclass[runningheads]{llncs}
\usepackage[T1]{fontenc}
\usepackage{cite}
\usepackage{booktabs}
\usepackage{multirow}
\usepackage{graphicx}
\usepackage{array}
\usepackage{wrapfig}
\usepackage{hyperref}
\usepackage{placeins}

\usepackage[table]{xcolor}
\newcommand{\sd}[1]{{\scriptsize$\pm$#1}}
\definecolor{oursrow}{gray}{0.93}

\usepackage{xcolor}
\definecolor{refred}{HTML}{FF3B30}
\definecolor{surfyellow}{HTML}{D4B000}   
\definecolor{skullmag}{HTML}{D21BC6}
\definecolor{scalporange}{HTML}{FF5A1F}
\newcommand{\swatch}[1]{\textcolor{#1}{\rule[0.45ex]{1.1em}{1.4pt}}}

\usepackage{newtxtext}        
\usepackage{wrapfig}
\usepackage{amsmath}
\usepackage[varvw]{newtxmath}
\DeclareMathOperator*{\argmin}{arg\,min}
      
\usepackage{graphicx}

\begin{document}
\title{Characterization and Fast Simulation of Geometric Distortions in Low-Field MRI for Machine Learning Applications}
\titlerunning{Characterization and Fast Simulation of Geometric Distortions in Low-Field MRI}

\author{Tonmoy Hossain\inst{1} \and
Alexandra Grace Roberts\inst{1} \and
Mark Olchanyi\inst{1,2} \and
Jack Kimberly\inst{3} \and
Jose Miguel Algar\'{i}n-Guisado\inst{4} \and
Joseba Alonso\inst{4} \and
Alfonso R\'{i}os\inst{5} \and
Pablo Garc\'{i}a Crist\'{o}bal\inst{4} \and
Joan Benlloch\inst{5} \and
Laia Porcar\inst{5} \and
James Gholam\inst{6} \and
Dinank Gupta\inst{1} \and
Sarah Altman\inst{2} \and
Andrew Webb\inst{7} \and
Ed X. Wu\inst{8} \and
Derek Jones\inst{6} \and
Neha Koonjoo\inst{1} \and
Annabel Sorby-Adams\inst{1} \and
Clarissa Z. Cooley\inst{1} \and
Matthew S. Rosen\inst{1} \and
W. Taylor Kimberly\inst{1} \and
Juan Eugenio Iglesias\inst{1,2,9}}
\authorrunning{T. Hossain et al.}   
\institute{Harvard Medical School and Massachusetts General Hospital, USA \and
Massachusetts Institute of Technology, USA \and
Montgomery County Public Schools, USA \and
Institute for Instrumentation in Molecular Imaging (i3M), CSIC and \\Universitat Polit\`{e}cnica de Val\`{e}ncia, Spain \and
PhysioMRI Tech S.L., Spain \and
Cardiff University, UK \and
University of Illinois Urbana-Champaign, USA \and
The University of Hong Kong, Hong Kong \and
University College London, UK}
\maketitle             
\begin{abstract}

Low-field (LF) MRI could expand neuroimaging access through reduced costs and infrastructure requirements, including portable bedside systems. Learning-based analysis can help overcome limited resolution and signal-to-noise ratio, but supervised training often requires aligned high-field references. Geometric distortions compromise this alignment and confound morphometry. Machine learning has the potential to disentangle these effects but requires representative training data (distortion fields) beyond generic deformation augmentation.
Here we introduce a fast, data-driven distortion simulator informed by phantom measurements across LF systems and sites. Empirical radial profiles of distortion based on bending energy define a spatially weighted Gaussian prior over B-spline coefficients, enabling on-the-fly GPU generation of dense fields in $0.86\pm0.08$\,ms without repeated factorization. Coupling this model with anatomy-conditioned synthesis generates distorted-undistorted training pairs with known correspondences across contrasts and resolutions.
We evaluate the simulator for high- to low-field registration to obtain aligned references for supervised LF learning. Across two independent cohorts, distortion simulation reduces average symmetric surface distance (ASSD) along the external anatomical surface by $9$--$13\%$ relative to training without it, while our registration model achieves $16$--$39\%$ lower ASSD and $30$--$40\times$ lower bending energy than pretrained SynthMorph. Potential applications include longitudinal registration separating biological change from distortion, segmentation, quantitative morphometry, and cross-scanner generalization.

\end{abstract}
\section{Introduction}

\begin{figure}[t]
    \centering
    \includegraphics[width=\linewidth]{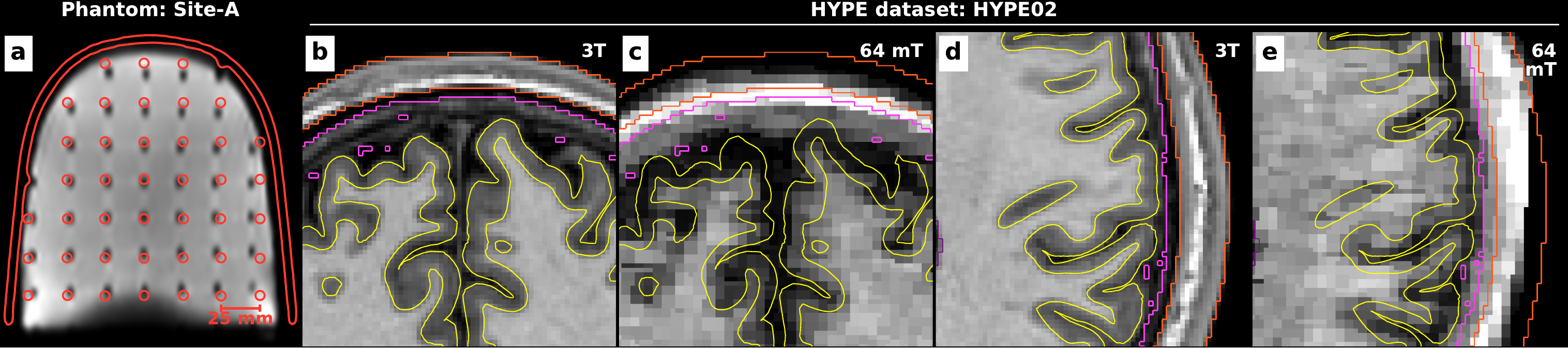}
    \caption{\textbf{Geometric distortion at 64\,mT (Hyperfine Swoop) grows away from the isocenter.} \textbf{(a)}~Site-A phantom at 64\,mT: imaged grid drifts increasingly from \swatch{refred}~reference position toward the phantom edge (bar: 25\,mm marker spacing). \textbf{(b--e)}~Axial close-ups of the frontal and lateral head edges of a subject from the public HYPE dataset~\cite{vavsa2025ultra}, each shown as a pair: 3T scan with surfaces and segmentation overlaid (left), and 64\,mT scan acquired two days later (right) with the same contours from the rigidly registered 3T scan (\swatch{surfyellow}~white and pial surfaces, \swatch{skullmag}~skull, \swatch{scalporange}~extra-cerebral soft tissue), revealing geometric distortion strongest at the head periphery.}
    \label{fig:introFig}
\end{figure}

Low-field (LF) MRI, e.g., under 200mT, provides new opportunities for neuroimaging by relaxing the physical, infrastructural, and economic constraints of high-field (HF) systems. Portable LF MRI further extends neuroimaging beyond dedicated scanner suites to bedside assessment, point-of-care imaging, and resource-limited settings. Beyond diagnostic applications, LF MRI holds potential for quantitative anatomical assessment and longitudinal monitoring through more frequent examinations~\cite{sorby2024portable,marques2019low,sorby2026role}. Learning-based methods can help extract anatomical information despite limited resolution and signal-to-noise ratio, but supervised approaches often require accurately aligned HF images or HF-derived labels as training references. Unfortunately, geometric distortions (GDs) compromise this alignment and the reliability of anatomical measurements~\cite{iglesias2026accuracy,jovicich2006reliability,ljungberg2025characterization}. Accounting for GDs is therefore important both for constructing spatially consistent training targets and for distinguishing anatomical variation from imaging-induced deformation.

Geometric distortion in MRI reflects spatial encoding errors that displace anatomical structures from their true locations~\cite{jovicich2006reliability,schote2026reference,owrangi2018mri}. Although extensively studied in HF MRI, these errors remain relevant at LF, where different scanner designs and field configurations warrant dedicated characterization. Multi-site measurements of portable LF systems demonstrate spatially nonuniform distortions that increase toward the periphery of the imaging volume~\cite{ljungberg2025characterization}, as illustrated by our phantom and paired HF--LF acquisitions in Fig.~\ref{fig:introFig}. Such distortions compromise the reliability of segmentation and registration. Local expansion or contraction of anatomical structures biases segmentation-derived measurements of size, shape, and volume, even when anatomical boundaries are accurately delineated~\cite{jovicich2006reliability}. Similarly, registration-derived deformations capture both GDs and genuine anatomical differences, confounding estimates of within-subject changes in longitudinal imaging and inter-subject variability in atlas-based analyses~\cite{iglesias2026accuracy,gao2026subject}.

Strategies for mitigating GDs depend on scanner hardware. LF systems often employ resistive electromagnets or permanent magnet assemblies, including Halbach arrays, whose field configurations differ from those of conventional superconducting HF systems. Magnet geometry optimization and passive or active shimming improve main-field homogeneity, while calibrated reconstruction can account for spatial encoding imperfections~\cite{marques2019low,cooley2021portable}. Nevertheless, residual distortions motivate image-based approaches, including reference-based registration~\cite{walker2022development}. One important application is aligning HF references with LF acquisitions in their native, distorted geometry to provide corresponding targets for supervised LF learning~\cite{iglesias2026accuracy,dienstfrey2026database}; such alignment benefits from representative models of inter-scan geometric differences, without requiring recovery or correction of either scan's absolute distortion.

Learning-based methods offer a means of disentangling compounded effects, as demonstrated in several fields (e.g., speech separation~\cite{hershey2016deep} or reflectance-shading decomposition~\cite{narihira2015direct}), including MRI (e.g., for water-fat separation~\cite{goldfarb2019water}). In longitudinal MRI, DisMorph~\cite{fu2026texttt} demonstrates the feasibility of separating biological change from differential distortion using synthetic training data. The relevant objective is to distinguish contributions to the inter-scan deformation, without recovering each scan's absolute distortion. Such approaches depend on training data that adequately represent the effects to be disentangled. Generic deformation priors used for augmentation do not explicitly capture the spatial characteristics and variability measured in LF MRI. This motivates an empirically grounded probabilistic model of LF distortions that supports efficient, on-the-fly training data generation for registration and potentially other downstream tasks.

Here, we introduce a data-driven generative model of GDs in LF MRI that combines a spatially varying probabilistic formulation with a fast simulator for large-scale synthetic training data generation. The model is informed by systematic phantom measurements across nine LF MRI scanners. Our main contributions are:
\begin{itemize}
    \item \textbf{Geometric distortion characterization.} We estimate and reconstruct 3D distortion fields from phantom acquisitions across nine LF MRI scanners and quantify their spatial dependence.

    \item \textbf{Probabilistic distortion modeling.} We formulate an empirically calibrated bending energy prior that induces a Gaussian distribution over B-spline coefficients, accounting for position-dependent distortion smoothness and inter-acquisition variability.

    \item \textbf{Fast distortion simulation and MRI synthesis.} We enable fast GPU sampling through scalar-parameterized covariance and integrate the simulator into anatomy-conditioned synthesis of paired HF-LF images with known spatial correspondence.

    \item \textbf{HF-LF reference alignment.} We apply our simulator to training a registration network exclusively on synthetic MRI pairs and evaluate its generalization to real, unseen HF-LF acquisitions across field strengths, contrasts, and resolutions, supporting the construction of aligned HF references for supervised LF learning.
\end{itemize}

\section{Characterization of Geometric Distortions}
\label{sec:ChGeoDist}

As a first step toward building our probabilistic distortion model, we characterize GDs using grid phantoms scanned across LF systems. We estimate continuous distortion fields (Sec.~\ref{sec:dist_est}) and quantify their spatial distribution and variability (Sec.~\ref{sec:spat_char}).

\subsection{Distortion Field Estimation and Reconstruction}
\label{sec:dist_est}

Let $R:\Omega_r\rightarrow\mathbb{R}$ denote a geometrically accurate reference image of a phantom, obtained from CT, HF MRI, or a rendered CAD model, and $S:\Omega_s\rightarrow\mathbb{R}$ its LF scan. We establish $M$ corresponding landmarks $\{(\mathbf{x}_r^{(i)},\mathbf{x}_s^{(i)})\}_{i=1}^{M}$ by nonlinearly registering the reference to the scan and propagating grid intersections, followed by quality control and manual refinement where necessary. Only these checked correspondences are retained; the registration field is not treated as a distortion measurement elsewhere. Because the underlying encoding fields vary smoothly in space, we assume that the phantom grid resolves the dominant spatial variation of the distortion.

To account for phantom positioning, we estimate a rigid transformation
\begin{equation}
    T=\argmin_{T\in\mathrm{SE}(3)}\sum_{i=1}^{M}
    \left\|\mathbf{x}_s^{(i)}-T(\mathbf{x}_r^{(i)})\right\|_2^2.
\end{equation}
We define residual displacements relative to this rigid
alignment via centering and singular value decomposition of their cross-covariance
\begin{equation}
    \mathbf{p}^{(i)}=T(\mathbf{x}_r^{(i)}),
    \qquad \mathbf{u}^{(i)}=\mathbf{x}_s^{(i)}-\mathbf{p}^{(i)}.
    \label{eq:residual_disp}
\end{equation}

Gaussian process (GP) regression interpolates each displacement component $j\in\{1,2,3\}$ without requiring regularly arranged landmarks:
\begin{equation}
    \tilde{u}_j^{(i)}=f_j(\mathbf{p}^{(i)})+\epsilon_j^{(i)},
    \qquad f_j\sim\mathcal{GP}(0,k_j).
\end{equation}
Here, $\tilde{u}_j^{(i)}$ denotes the displacement component standardized to zero mean and unit variance, $\epsilon_j^{(i)}$ is independent Gaussian observation noise, and $k_j$ is an isotropic Mat\'ern kernel with $\nu=3/2$. Spatial coordinates are scaled by the phantom lattice spacing. The kernel variance, length scale, and noise variance are initialized to $1$, $1$, and $10^{-2}$, respectively, and optimized independently for each component by maximizing the log marginal likelihood with five random restarts. Posterior means, mapped back to physical units, yield the continuous field $\hat{\mathbf{u}}$.

\subsection{Spatial Characterization}
\label{sec:spat_char}

Our phantom data cover nine LF scanners (Table~\ref{tab:phantom_acquisitions}). The reference site contributes 17 acquisitions across three 64\,mT scanners (R1--R3), providing repeated measurements for calibration and characterization of inter-acquisition variability. The remaining six scanners (V1-V6) provide validation data for assessing consistency with the reference-site variability across scanner configurations; data from V1-V6  are excluded from calibration.

\begin{table}[t]
\centering
\caption{Phantom acquisitions. R1--R3 denote the reference scanners (17 acquisitions); V1--V6 denote the validation scanners (8 acquisitions).}
\label{tab:phantoms}
\begin{tabular}{lcccc}
\hline
Scanner & Field (mT) & Magnet type & Acquisitions & Grid (mm) \\
\hline
R1 & $64$  & Biplanar permanent     & $6$ & $25$   \\
R2 & $64$  & Biplanar permanent     & $2$ & $25$   \\
R3 & $64$  & Biplanar permanent     & $9$ & $25$   \\
V1 & $72$  & Cylindrical Halbach    & $1$ & $40.5$ \\
V2 & $87$  & Elliptical Halbach     & $1$ & $40.5$ \\
V3 & $6.5$ & Biplanar electromagnet & $3$ & $25$   \\
V4 & $135$ & Halbach                    & $1$ & $25$   \\
V5 & $55$  & Two-pole permanent     & $1$ & $15$   \\
V6 & $50$  & Halbach                    & $1$ & $20$   \\
\hline
\end{tabular}
\label{tab:phantom_acquisitions}
\end{table}

\begin{figure}[!t]
    \centering
    \includegraphics[width=\linewidth]{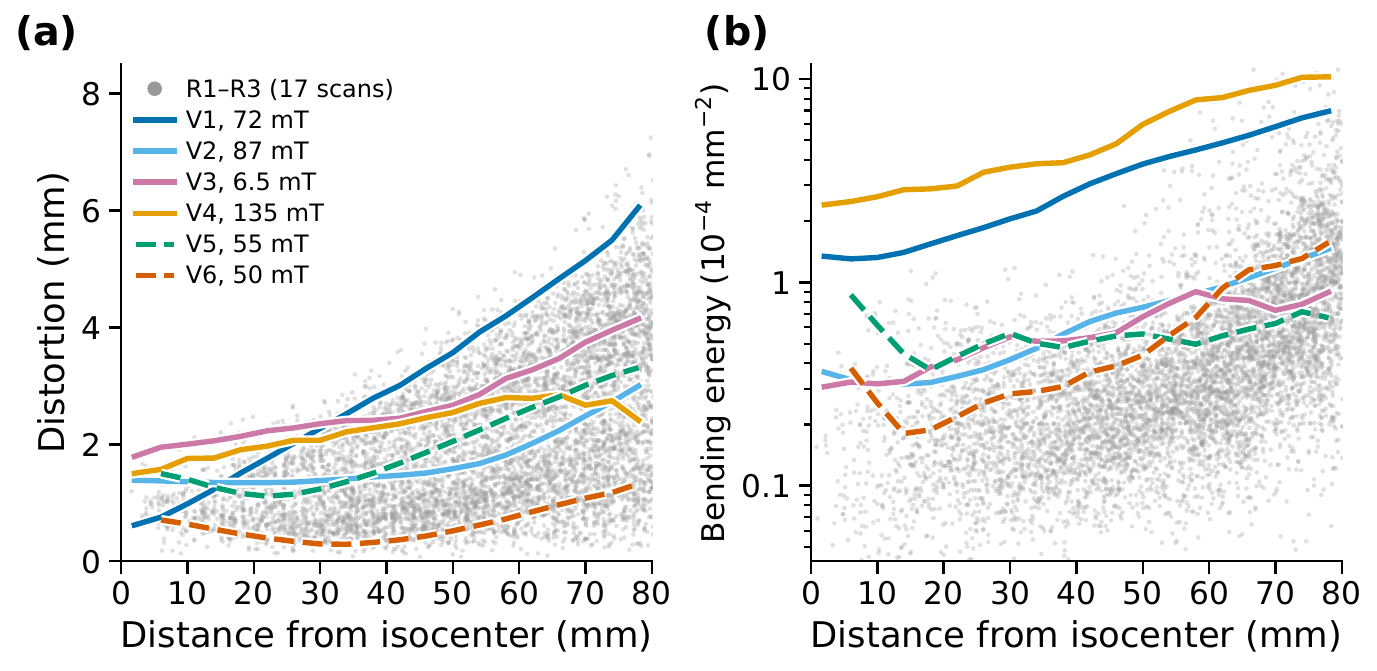}
    \caption{\textbf{Radial profiles of GD and bending energy across LF MRI scanners.} \textbf{(a)}~Distortion and \textbf{(b)}~bending energy. Points: control points of individual acquisitions of the reference scanners R1--R3 (64\,mT), reflecting both spatial and inter-acquisition variability. Lines: means of the validation scanners V1--V6; dashed lines: in-plane estimates. Bending energy is shown on a log scale (geometric means). Non-monotonic trends within 20\,mm of the isocenter are consistent with uncertainty in its estimated position.}
    \label{fig:radDistBend}
\end{figure}

Within spatially supported phantom regions, we summarize displacement magnitude and local bending energy by distance from the imaging isocenter, approximated by the center of the field of view of the acquisition. Bending energy is obtained from spline fits (Sec.~\ref{subsec:calib}). The observed peripheral increases and variation across repeated acquisitions (Fig.~\ref{fig:radDistBend}) are consistent with the radial power dependence of magnetic field harmonics~\cite{janke2004use,romeo1984magnet}. The validation scanners V1--V6 exhibit broadly similar peripheral increases, with approximately parallel log-scale bending-energy profiles despite upward offsets for V1 and V4 relative to the reference measurements (Fig.~\ref{fig:radDistBend}b). These trends suggest a common radial dependence with varying multiplicative scales, motivating our probabilistic radial model. We assume a rotationally invariant prior about the isocenter, such that curvature penalties depend only on radial distance. Sampled fields thus exhibit random angular structure without a preferred direction. Note that modeling geometry-specific angular patterns is left for future work.

%%%%%%%%%%%%%%%%%%%%%%%%%%%%%%%%%%%%%%%%%%%%

\section{Fast Simulation of Geometric Distortions}
\label{sec:dist_sim}

We use cubic B-splines and bending-energy regularization, established tools in deformable registration~\cite{rueckert1999nonrigid}. Our hierarchical model first samples a radial curvature-weighting profile, then a distortion field conditional on that profile.

\subsection{Probabilistic Distortion Model}
Let $\mathbf{d}_j \in \mathbb{R}^{q}$ contain the retained spline coordinates for displacement component $j$. We assume a hierarchical model, first sampling the scale $\kappa$ of a radial profile $g(r;\kappa) = \kappa r^{\alpha}$ with fixed exponent $\alpha$, and then the coefficients conditioned on this profile:
\begin{equation}
\kappa \sim \mathcal{N}_{\varepsilon}(\mu_\kappa, \sigma_\kappa^2), \qquad
\mathbf{d}_j \mid \kappa \sim \mathcal{N}\!\left(\mathbf{0}, \kappa\,\mathbf{Q}_\alpha^{-1}\right),
\end{equation}
where $\mathcal{N}_\varepsilon$ is a Gaussian truncated below $\varepsilon > 0$, and the displacement components are conditionally independent. The parameters $(\mu_\kappa,\sigma_\kappa,\alpha)$ are calibrated at the reference site (i.e., data from R1--R3; Sec.~\ref{subsec:calib}). Fixing $\alpha$ rather than modeling its variability enables reuse of a single covariance factor (Sec.~\ref{subsec:effDist}), at the cost of reduced variability in radial dependence. The field is represented as
\begin{equation}
\mathbf{u}(\mathbf{x}) = \mathbf{C}^\top \mathbf{b}(\mathbf{x}), \qquad \mathbf{C} = \mathbf{B}\mathbf{D},
\end{equation}
where $\mathbf{b}$ is the effective basis for $L$ physical control coefficients, including deterministic replicated boundary padding, $\mathbf{D} = [\mathbf{d}_1, \mathbf{d}_2, \mathbf{d}_3]$, and $\mathbf{B} \in \mathbb{R}^{L \times q}$ is an orthonormal basis. Affine displacement fields have zero bending energy, although replicated padding may alter the discrete null space. We therefore exclude null and numerically negligible modes of the discrete unweighted bending operator, such that $\mathbf{B}$ spans the fixed retained subspace. The normalized conditional log-density is
\begin{equation}
\log p(\mathbf{D} \mid \kappa) = -\frac{\operatorname{tr}(\mathbf{D}^\top \mathbf{Q}_\alpha \mathbf{D})}{2\kappa} + \frac{3}{2}\log\det\mathbf{Q}_\alpha - \frac{3q}{2}\log(2\pi\kappa).
\end{equation}
Its quadratic term is a weighted bending energy:
\begin{equation}
\frac{\operatorname{tr}(\mathbf{D}^\top \mathbf{Q}_\alpha \mathbf{D})}{2\kappa}
= \sum_{i=1}^{L}\sum_{j=1}^{3} \frac{\lVert \nabla^2 u_j(\mathbf{x}_i) \rVert_F^2}{\kappa\,\bar{r}_i^{\alpha}},
\qquad \mathbf{Q}_\alpha = 2\,\mathbf{B}^\top \mathbf{K}_\alpha \mathbf{B}.
\label{eq:bendEn}
\end{equation}
Here, $\nabla^2 u_j$ denotes the Hessian, and $\mathbf{K}_\alpha$ is assembled from analytic second derivatives of the spline basis with radial weights $r_i^{-\alpha}$. The profile $g(r;\kappa)=\kappa r^\alpha$ controls the penalty, not directly the expected local bending energy, which depends on the full covariance.

\subsection{Efficient Distortion Field Generation}
\label{subsec:effDist}
Since $\alpha$ is fixed, we precompute the covariance factor $\mathbf{A}_\alpha$ satisfying $\mathbf{Q}_\alpha^{-1} = \mathbf{A}_\alpha\mathbf{A}_\alpha^\top$ once and reuse it for all realizations. For each realization, we sample $\kappa$ and the spline coefficients as
\begin{equation}
\mathbf{C} = \sqrt{\kappa/\gamma}\,\mathbf{B}\mathbf{A}_\alpha\mathbf{Z}, \qquad Z_{ij} \overset{\text{iid}}{\sim} \mathcal{N}(0,1),
\end{equation}
where $\mathbf{Z} \in \mathbb{R}^{q \times 3}$ and $\gamma > 0$ controls distortion strength, with $\gamma = 1$ recovering the unscaled conditional prior. As curvature-based calibration does not directly constrain displacement magnitudes, we sample $\gamma$ log-uniformly from $[\gamma_{\min},\gamma_{\max}]$ during training to vary distortion strength while preserving the radial structure of the prior. Reusing the covariance factor eliminates repeated $\mathcal{O}(q^3)$ matrix factorization, reducing matrix--vector operations followed by separable spline evaluation on the GPU.

For robustness to variations in anatomical positioning, the sampled distortion field can be rotated by $\mathbf{O} \in SO(3)$, with Euler angles independently sampled from $\mathcal{U}(-\theta, \theta)$, and its isocenter perturbed as $\mathbf{c} = \mathbf{c}_0 + \boldsymbol{\delta}$, where $\mathbf{c}_0$ denotes the acquisition volume center and $\delta_i \overset{\text{iid}}{\sim} \mathcal{U}(-\tau, \tau)$. The resulting spatial transformation is
\begin{equation}
\phi(\mathbf{x}) = \mathbf{x} + \mathbf{O}\,\mathbf{u}\!\left(\mathbf{O}^\top(\mathbf{x} - \mathbf{c})\right),
\end{equation}
with $\mathbf{u}$ defined in isocenter-centered coordinates. This transforms both sampling locations and displacement vectors without modifying the covariance factor, with evaluation restricted to the transformed spline domain.

On an NVIDIA RTX PRO 6000 Blackwell GPU, dense $192\times224\times192$ distortion fields are generated in $0.86\pm0.08$\,ms after one-time covariance construction and factorization ($\sim300$\,ms).

\subsection{Empirical Model Calibration}
\label{subsec:calib}
The prior is defined through a radially weighted curvature penalty (Eq.~\ref{eq:bendEn}). Under this Gaussian prior, each eigenmode of $\mathbf{Q}_\alpha$ contributes on average equally to the weighted energy, so where the weight varies slowly, the expected local bending energy scales approximately with $\kappa r^{\alpha}$, up to a global factor absorbed by $\gamma$ (Sec.~\ref{subsec:effDist}). We therefore calibrate the prior directly on curvature, matching $\kappa r^{\alpha}$ to the bending energy observed in the reference phantoms. This moment-matching heuristic yields closed-form estimates from few acquisitions. For each of the $N = 17$ reference acquisitions, we fit cubic B-splines to the measured displacements and evaluate their bending energy $E_n(\mathbf{x}_i)$ at the measured lattice points. Motivated by the approximately power-law radial increase in Fig.~\ref{fig:radDistBend}b, we estimate a shared radial exponent through pooled log-linear regression,
\begin{equation}
\log E_n(\mathbf{x}_i) = \beta + \alpha \log r_i + \epsilon_{n,i},
\end{equation}
where $\beta$ denotes the intercept and $\epsilon_{n,i}$ the regression residual, and keep $\alpha$ fixed thereafter. Given $\alpha$, we estimate the acquisition-specific curvature scale as
\begin{equation}
\kappa_n = \operatorname*{median}_i \frac{E_n(\mathbf{x}_i)}{r_i^{\alpha}},
\end{equation}
where the median reduces sensitivity to local curvature extremes. The empirical mean and standard deviation of $\{\kappa_n\}_{n=1}^{N}$ determine $\mu_\kappa$ and $\sigma_\kappa$, so that inter-acquisition variability enters through $\kappa$. Calibration on the reference phantom measurements yields $\alpha=2.72$ and $(\mu_\kappa,\sigma_\kappa)=(7.29,1.33)\times10^{-10}$.

\section{Modeling Geometric Distortion in Downstream Applications}
\label{sec:dist_learning}

\begin{figure}[t]
    \centering
    \includegraphics[width=0.9\linewidth, trim=0 0 0 0, clip]{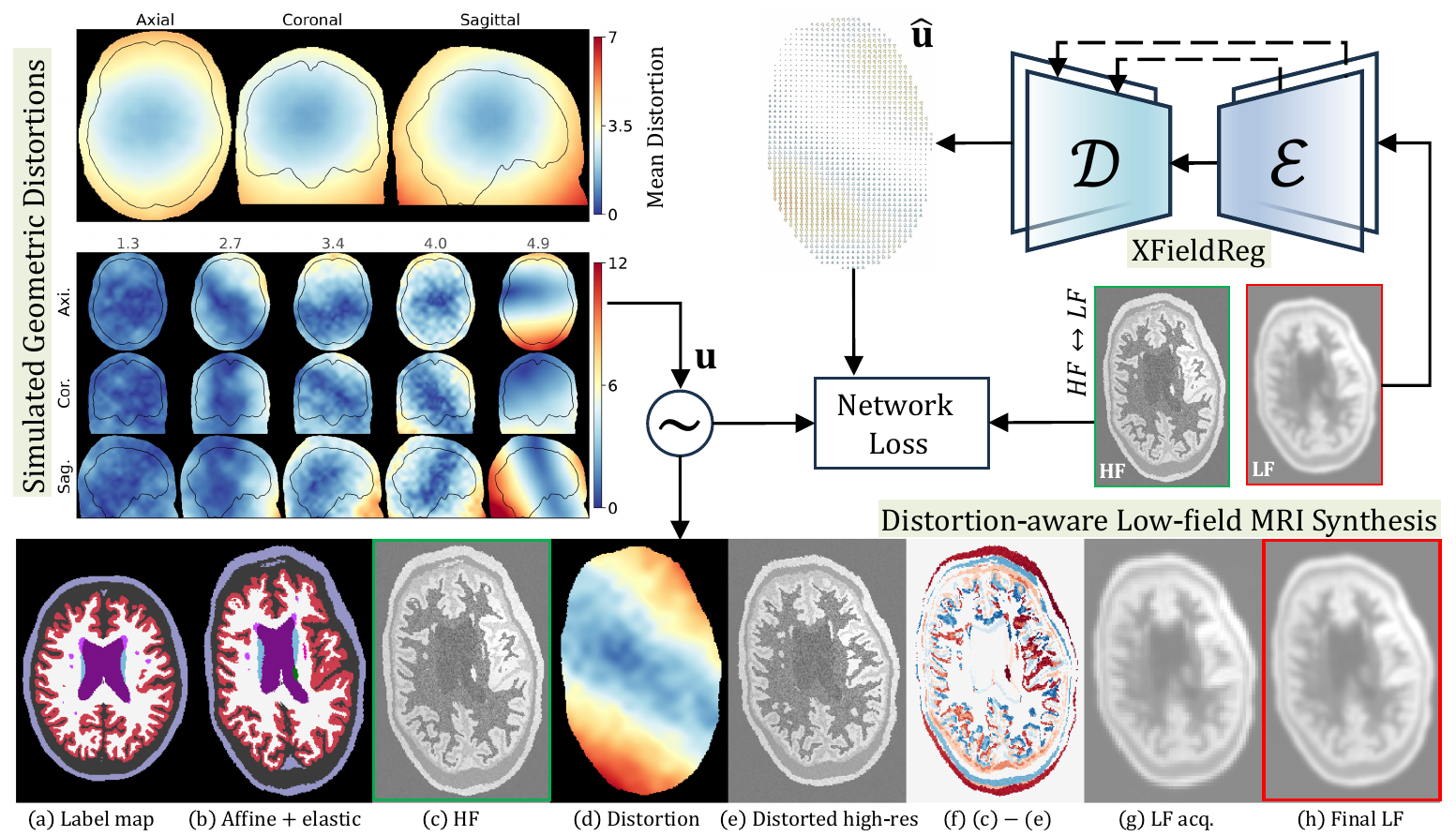}
    \caption{\textbf{Overview of the proposed framework.} \emph{Simulated Geometric Distortions} are sampled on the fly from our calibrated model (Sec.~3). \emph{Distortion-aware LF MRI Synthesis} (Sec.~\ref{sec:synth_gen}): a label map (a) is affinely and elastically transformed (b) and rendered as the HF image (c); a sampled distortion $\mathbf{u}$ (d) warps the HF image (e), with the intensity difference (f), followed by LF resolution degradation (g) and resampling onto the common grid (h). \texttt{XFieldReg} (Sec.~\ref{sec:registration}): an encoder--decoder network registers the HF--LF pair bidirectionally, predicting $\hat{\mathbf{u}}$ supervised by $\mathbf{u}$.} 
    \label{fig:model}
\end{figure}

Our framework enables on-the-fly simulation of LF-like GDs for training neural networks across diverse applications (Fig.~\ref{fig:model}). We demonstrate its utility in learning-based HF--LF MRI registration.

\subsection{Domain-Randomized HF--LF Synthesis with a Distortion Prior}
\label{sec:synth_gen}

Given an anatomical label map $S_0$, we first sample a spatial transformation $\psi$ to generate a reference anatomy $S=S_0\circ\psi$. To simulate LF acquisitions, we sample a GD field $\mathbf{u}_{\mathrm{GD}}$ from our calibrated distortion prior (Sec.~\ref{subsec:effDist}) and compose its associated transformation $\phi_{\mathrm{GD}}=\mathrm{Id}+\mathbf{u}_{\mathrm{GD}}$ with random local deformations and a small rigid transformation, yielding $\phi=\mathrm{Id}+\mathbf{u}$; for a fraction of pairs, $\phi$ is instead a generic smooth deformation. The anatomical label maps are $S_{\mathrm{HF}}=S$ and $S_{\mathrm{LF}}=S\circ\phi$, with known spatial correspondences given by $\phi$ and its numerical inverse. Building on SynthSeg/SynthSR~\cite{billot2023synthseg,iglesias2023synthsr,hoffmann2024anatomy}, we synthesize images from both label maps by sampling label-specific Gaussian intensity distributions and a spatially varying bias field, shared across the pair, and degrade the resolution of the latter to obtain $I_{\mathrm{LF}}$, retaining the former as $I_{\mathrm{HF}}$.

\subsection{Learning-Based HF--LF MRI Registration}
\label{sec:registration}

Let $f_\theta$ denote our distortion-prior cross-field registration network (\texttt{XFieldReg}), parameterized by trainable weights $\theta$. We assign the synthesized HF and LF image--label pairs (Sec.~\ref{sec:synth_gen}) to moving $(I_m,S_m)$ and fixed $(I_f,S_f)$ pairs in either order. The network estimates a stationary velocity field $\mathbf{v}=f_{\boldsymbol{\theta}}(I_m,I_f)$, from which $\hat{\mathbf{u}}$ is obtained via scaling and squaring, yielding the spatial transformation $\hat{\phi}=\mathrm{Id}+\hat{\mathbf{u}}$.

Denoting the ground-truth displacement by $\mathbf{u}$, obtained from $\phi$ or its numerical inverse depending on the registration direction, we optimize $\boldsymbol{\theta}$ by minimizing
\begin{equation}
    \mathcal{L}(\boldsymbol{\theta}) =
    \lambda_{\mathrm{EPE}}\mathcal{L}_{\mathrm{EPE}}(\hat{\mathbf{u}},\mathbf{u})
    + \lambda_{\mathrm{Dice}}\mathcal{L}_{\mathrm{Dice}}(S_m\circ\hat{\phi},S_f)
    + \lambda_{\mathrm{smooth}}\mathcal{L}_{\mathrm{smooth}}(\hat{\mathbf{u}}),
    \label{eq:reg_loss}
\end{equation}
where $\mathcal{L}_{\mathrm{EPE}}$ measures mean endpoint error (mm) within the head, $\mathcal{L}_{\mathrm{Dice}}$ denotes soft Dice loss, and $\mathcal{L}_{\mathrm{smooth}}$ penalizes squared displacement gradients of $\hat{\mathbf{u}}$. The smoothness term enforces spatial regularity beyond pointwise displacement supervision. 

\section{Experimental Evaluation}
\label{sec:exps}

\noindent{\textbf{Distortion-simulated Training Pairs.}} We use anatomical label maps of $331$ ADNI-3 subjects~\cite{weiner2017alzheimer} for on-the-fly synthesis of HF--LF image pairs with diverse anatomies, contrasts, resolutions, and spatially varying GDs (Sec.~\ref{sec:synth_gen}). The registration network is trained exclusively on these synthetic pairs, supervised by the simulated displacement fields and the corresponding anatomical labels.

\noindent{\textbf{Evaluation Data.}} We evaluate zero-shot generalization on paired real HF--LF acquisitions from two independent cohorts with distinct imaging protocols and resolutions.
\begin{enumerate}
    \renewcommand{\labelenumi}{(\roman{enumi})}
    \item \textbf{KCL-HYPE.} The dataset comprises $23$ healthy adults ($20$--$69$ years) scanned on two $64$\,mT Swoop systems (Hyperfine) and a $3$\,T SIGNA Premier (GE Healthcare)~\cite{vavsa2025ultra}. LF acquisitions include isotropic and anisotropic T1w and T2w images across multiple orientations, with corresponding $1$\,mm isotropic $3$\,T references.
    \item \textbf{Leiden.} The dataset comprises healthy volunteers scanned at the Leiden University Medical Center on a $64$\,mT Swoop system (Hyperfine) and a $3$\,T Philips scanner~\cite{van2024paired}, with T1w, T2w, FLAIR, and diffusion acquisitions. LF T1w images are anisotropic ($1.6\times1.6\times5$\,mm), and the $3$\,T protocol includes both a high-resolution and a matched low-resolution ($1.4\times1.4\times5$\,mm) acquisition. We use the $10$ subjects with paired $64$\,mT and $3$\,T T1w scans, both with $5$\,mm slice thickness.
\end{enumerate}

\noindent{\textbf{Baseline Model.}} In the absence of established learning-based HF--LF registration methods, we select SynthMorph~\cite{hoffmann2024anatomy} given its shared contrast-agnostic learning paradigm. For a controlled comparison, we train SynthMorph (TR) using our synthesis pipeline with generic elastic deformations and no displacement supervision, as in SynthMorph. Our ablated model (w/o Dist.) retains displacement supervision under the same deformations, isolating the contribution of distortion simulation. We also evaluate pretrained SynthMorph (PR) without fine-tuning, using its default regularization, to assess its ability to accommodate HF--LF geometric differences.

\noindent{\textbf{Evaluation Metrics.}} We assess anatomical alignment by comparing warped and independently obtained target segmentations. Given the radial increase in distortion magnitude observed in phantom measurements (Fig.~\ref{fig:radDistBend}), we prioritize the average symmetric surface distance (ASSD, mm) of brain and head boundaries. We also report structure-wise ASSD and Dice coefficients for internal anatomy and the 95th-percentile Hausdorff distance (HD95, mm) for larger boundary discrepancies. To assess deformation regularity, we compute bending energy, quantifying field smoothness.

\noindent{\textbf{Implementation Details.}} We independently affine-register all scans to the MNI152 template using NiftyReg~\cite{modat2014global} and resample to $1$\,mm isotropic resolution, ensuring consistent spatial initialization across methods. We obtain brain and extracerebral segmentations using SuperSynth~\cite{billot2023synthseg,iglesias2023synthsr}. For distortion simulation, we bound radial distances to $[h/2,r_{\max}]$ ($h$: spline control spacing; $r_{\max}$: calibration limit) and empirically set $(\gamma_{\min},\gamma_{\max})=(6,50)$ based on the displacement magnitudes of the unscaled prior. We adopt a 3D U-Net~\cite{balakrishnan2019voxelmorph,hoffmann2021synthmorph} to capture multiscale anatomical features while preserving spatial detail. The network predicts a stationary velocity field at half resolution, integrated using $7$ scaling-and-squaring steps before upsampling to full resolution. Full-head images are normalized by their $99.5$th intensity percentile. We train for $100$k iterations using AdamW with  initial learning rate of $3\times10^{-5}$, cosine learning rate decay, and bfloat16 precision on a single NVIDIA L40S GPU. As synthetic validation loss has limited utility~\cite{billot2023synthseg,hoffmann2021synthmorph}, we evaluate the final checkpoint without dataset-specific fine-tuning.

\subsection{Cross-Field Registration on Real MRI}
We evaluate the contribution of the proposed distortion prior on KCL-HYPE and Leiden by comparing our network trained with and without distortion simulation. Both variants are compared with SynthMorph, both pretrained (PR) and trained (TR) on our data with its original loss. Both registration directions (LF$\rightarrow$HF and HF$\rightarrow$LF) are evaluated, with metrics averaged across directions for each subject. Affine-only alignment serves as a reference for assessing improvements from deformable registration. For Leiden, evaluation is restricted to the field of view shared by both acquisitions. Statistical significance relative to pretrained SynthMorph is assessed using a two-sided Wilcoxon signed-rank test on paired subject-level measurements.

\begin{table}[t]
\centering
\caption{\textbf{Registration of real LF (64\,mT) and HF (3\,T) MRI.} Mean\sd{SD} across subjects, averaging both registration directions. Head ASSD and HD95 assess head boundaries; Periph. measures mean structure-boundary distance 80--120\,mm from the head centre, where larger distortions are expected. Brain ASSD and Dice assess brain structures. Distances are in mm. Leiden is evaluated within the shared field of view. PR: pretrained; TR: trained on our data with SynthMorph loss; Dist.: distortion simulation. Best per column and dataset in \textbf{bold}; $^{*}$significantly better than PR (paired Wilcoxon, $p<0.05$).}
\label{tab:registration}
\setlength{\tabcolsep}{4pt}
\renewcommand{\arraystretch}{1.2}
\resizebox{\linewidth}{!}{%
\begin{tabular}{cl ccc cc}
\toprule
 & & \multicolumn{3}{c}{\textbf{Distortion-sensitive}} & \multicolumn{2}{c}{\textbf{Brain}} \\
\cmidrule(lr){3-5}\cmidrule(lr){6-7}
 & Method & Head ASSD$\downarrow$ & Periph.$\downarrow$ & HD95$\downarrow$ & ASSD$\downarrow$ & Dice$\uparrow$ \\
\midrule
\multirow{5}{*}{\rotatebox[origin=c]{90}{\textbf{KCL-HYPE}}}
 & Affine           & 1.82\sd{0.25} & 1.50\sd{0.13} & 5.26\sd{1.28} & 1.39\sd{0.15} & 0.755\sd{0.013} \\
 & SynthMorph (PR)  & 1.57\sd{0.25} & 1.21\sd{0.09} & 4.63\sd{1.47} & \textbf{0.98}\sd{0.08} & \textbf{0.798}\sd{0.013} \\
 & SynthMorph (TR)  & 1.52\sd{0.27} & 1.19\sd{0.11} & 4.57\sd{1.47} & 1.28\sd{0.14} & 0.757\sd{0.012} \\
 & \texttt{XFieldReg} (w/o Dist.) & 1.10\sd{0.29} & 1.01\sd{0.13} & 3.96\sd{1.75} & 1.10\sd{0.12} & 0.781\sd{0.013} \\
\rowcolor{oursrow}
\cellcolor{white}\multirow{-5}{*}{\rotatebox[origin=c]{90}{\textbf{KCL-HYPE}}}
 & \texttt{XFieldReg} (w/ Dist.)  & \textbf{0.96}\sd{0.25}$^{*}$ & \textbf{0.93}\sd{0.11}$^{*}$ & \textbf{3.47}\sd{1.62}$^{*}$ & 1.18\sd{0.11} & 0.791\sd{0.012} \\
\midrule
\multirow{5}{*}{\rotatebox[origin=c]{90}{\textbf{Leiden}}}
 & Affine           & 2.18\sd{0.24} & 1.41\sd{0.13} & 5.74\sd{0.67} & 1.09\sd{0.14} & 0.757\sd{0.039} \\
 & SynthMorph (PR)  & 1.90\sd{0.24} & 1.19\sd{0.10} & 5.16\sd{0.66} & \textbf{0.75}\sd{0.06} & 0.769\sd{0.039} \\
 & SynthMorph (TR)  & 2.00\sd{0.24} & 1.28\sd{0.14} & 5.57\sd{0.78} & 0.99\sd{0.12} & 0.694\sd{0.037} \\
 & \texttt{XFieldReg} (w/o Dist.) & 1.76\sd{0.30} & 1.22\sd{0.15} & 5.49\sd{1.04} & 0.94\sd{0.12} & 0.767\sd{0.038} \\
\rowcolor{oursrow}
\cellcolor{white}\multirow{-5}{*}{\rotatebox[origin=c]{90}{\textbf{Leiden}}}
 & \texttt{XFieldReg} (w/ Dist.)  & \textbf{1.60}\sd{0.29}$^{*}$ & \textbf{1.15}\sd{0.14} & \textbf{5.14}\sd{1.06} & 0.91\sd{0.12} & \textbf{0.777}\sd{0.035} \\
\bottomrule
\end{tabular}}
\end{table}

Table~\ref{tab:registration} demonstrates the benefit of distortion-specific training, particularly in peripheral anatomy. Across both datasets, our model achieves $1.2$--$1.6\times$ lower head ASSD than pretrained SynthMorph, with statistically significant improvements and no folding. Bending energy decreases from $220$ to $5.5$ and from $114$ to $3.8$ ($\times10^{-4}$) on KCL-HYPE and Leiden, respectively, corresponding to a $30$--$40\times$ reduction. Incorporating the proposed distortion prior further reduces head ASSD by $9$--$13\%$ relative to our model without distortion simulation, alongside improvements in peripheral distances and HD95. Pretrained SynthMorph employs a high-capacity network explicitly optimized for brain-ROI Dice~\cite{hoffmann2024anatomy}; our model nevertheless achieves comparable Dice. Despite SynthMorph's high-capacity network being explicitly optimized for brain-ROI Dice~\cite{hoffmann2024anatomy}, our model achieves comparable overlap with markedly lower bending energy and extracerebral errors. These differences suggest that accurate ROI overlap alone does not ensure reliable correspondences beyond ROI boundaries. Lower displacement errors against synthetic ground truth (Fig.~\ref{fig:radialProf}) further support the superiority of our model in estimating HF--LF distortions.

\subsection{Radial Alignment Evaluation across Real and Simulated Distortions}
Motivated by the distance-dependent distortion observed in phantom measurements (Fig.~\ref{fig:radDistBend}), we investigate whether distortion-specific training preferentially improves peripheral alignment. We compute nearest-point distances between fixed and corresponding warped anatomical boundaries, grouped into $20$\,mm radial bins relative to the head centroid (a proxy for the imaging isocentre) and averaged across both registration directions per subject. Using the same trained models, we additionally evaluate $100$ synthetic HF--LF pairs in both registration directions, with $20$ pairs per $1.2$\,mm distortion bin over $0$--$6$\,mm. Peak distortion is defined as the 99th percentile of $\|\mathbf{u}_{\mathrm{GD}}\|_2$ within the anatomical foreground, while displacement error is evaluated against the full ground-truth field $\mathbf{u}$ alongside brain Dice.

\begin{figure}[t]
    \centering
    \includegraphics[width=0.495\linewidth]{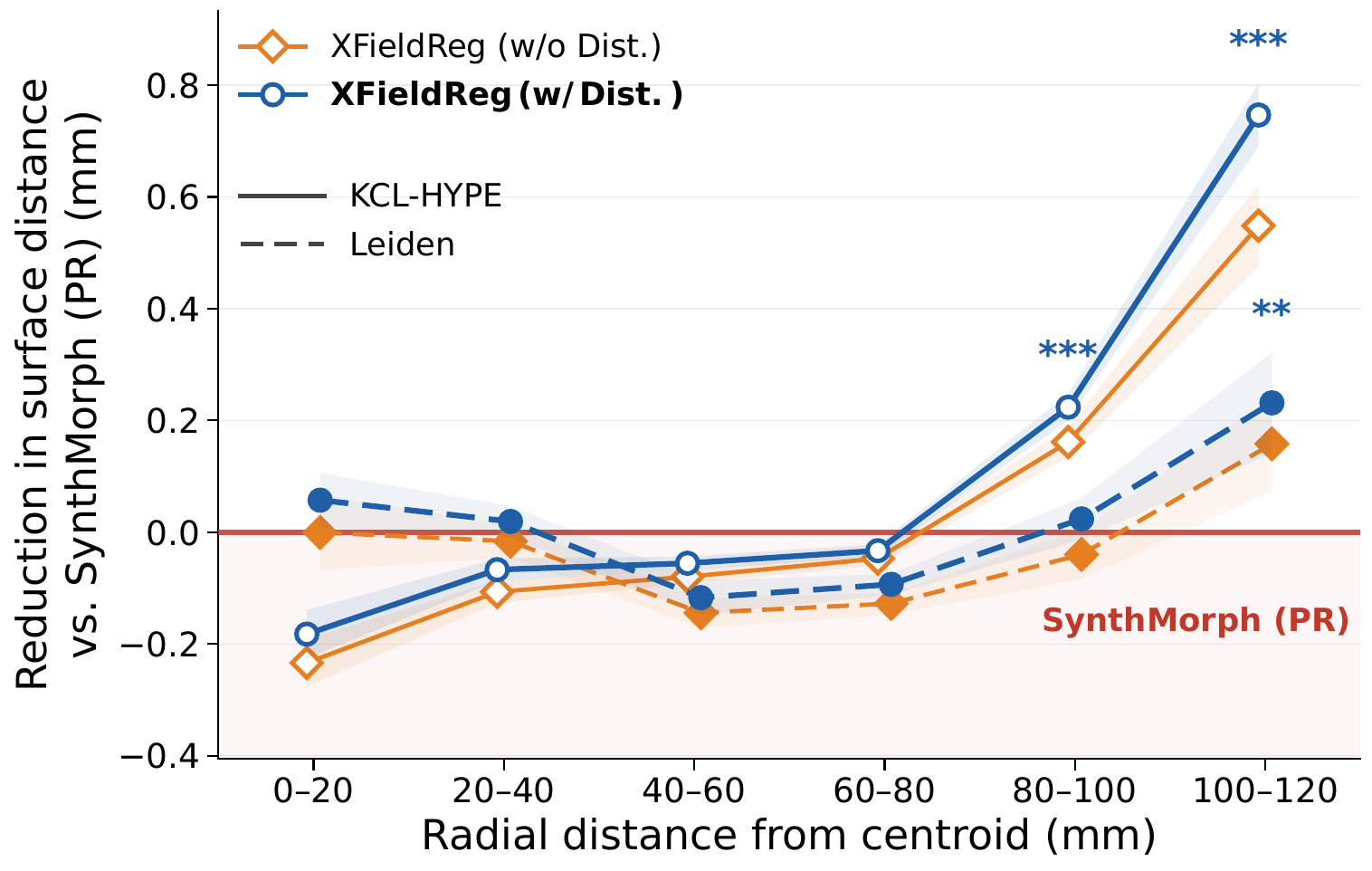}\hfill
    \includegraphics[width=0.495\linewidth]{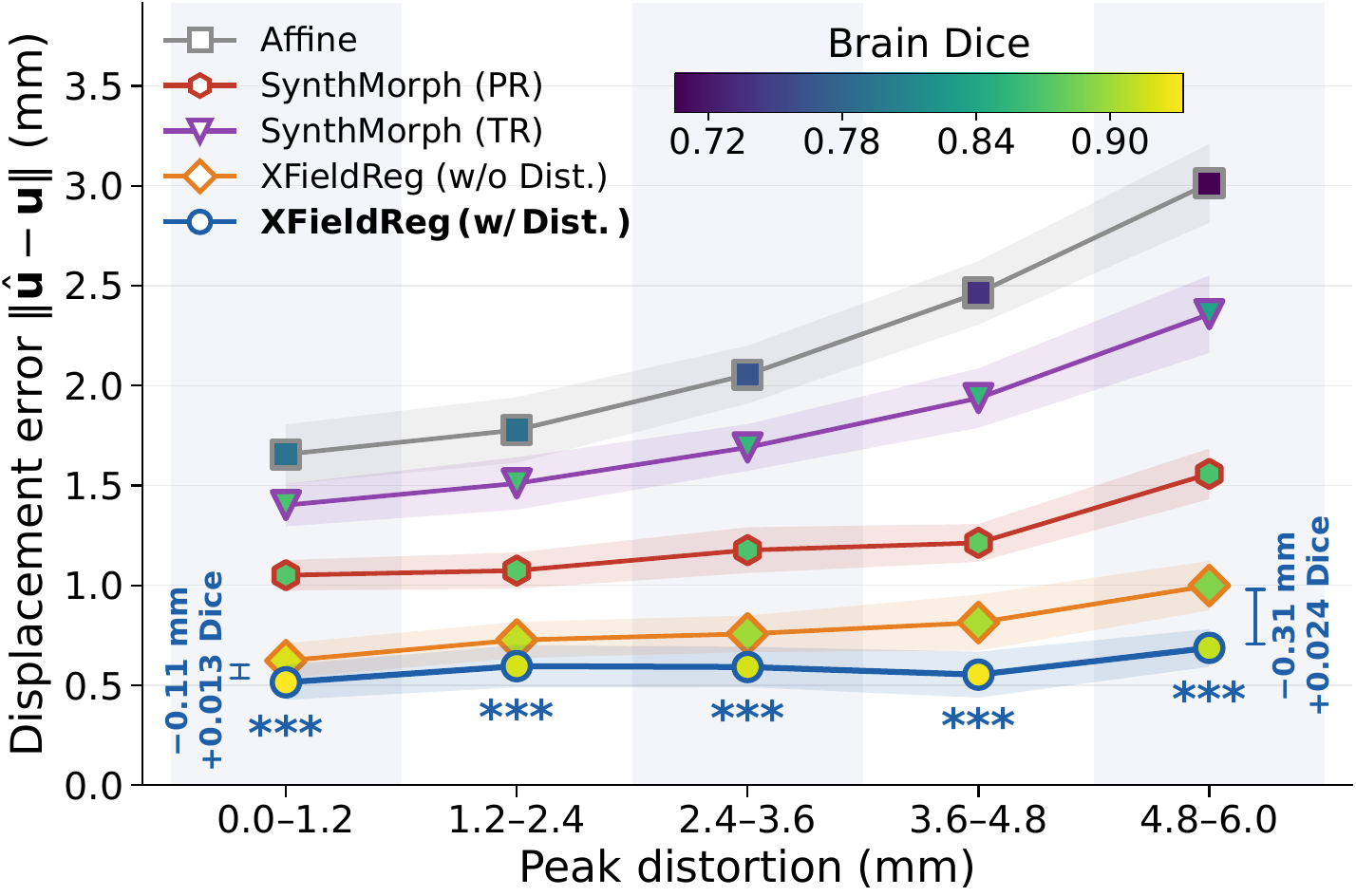}
    \caption{\textbf{Evaluation under spatially varying GDs.} \textbf{(Left)} Radial reduction in surface distances relative to pretrained SynthMorph on KCL-HYPE and Leiden; positive values indicate improved alignment. \textbf{(Right)} Displacement error and brain Dice (marker colour) across peak distortion magnitudes on synthetic HF--LF pairs. $^{**}p<0.01$, $^{***}p<0.001$ (paired Wilcoxon signed-rank tests comparing our model with SynthMorph (PR; left) and Ours (w/o Dist.; right)}
    \label{fig:radialProf}
\end{figure}

Fig.~\ref{fig:radialProf} (left) shows increasing alignment gains are concentrated toward the anatomical periphery, with our full model reducing boundary errors relative to pretrained SynthMorph by $0.76$\,mm on KCL-HYPE ($p<0.001$) and $0.23$\,mm on Leiden ($p<0.01$) in the outermost radial bin. On in-distribution synthetic pairs (right), our model consistently achieves the lowest displacement error and highest brain Dice, maintaining submillimetre accuracy across all distortion ranges. The benefit of distortion simulation increases with distortion magnitude, yielding up to $0.31$\,mm lower displacement error and $0.024$ higher Dice over our ablated model. These findings support the effectiveness of distortion-specific training and its applicability to unseen real acquisitions.

\subsection{Qualitative Assessment of Spatial Correspondence}

Given cross-field differences in tissue contrast, we overlay HF-derived anatomical contours on the LF images before and after alignment to the HF reference space.

\begin{figure}[htbp]
    \centering
    \includegraphics[width=\linewidth]{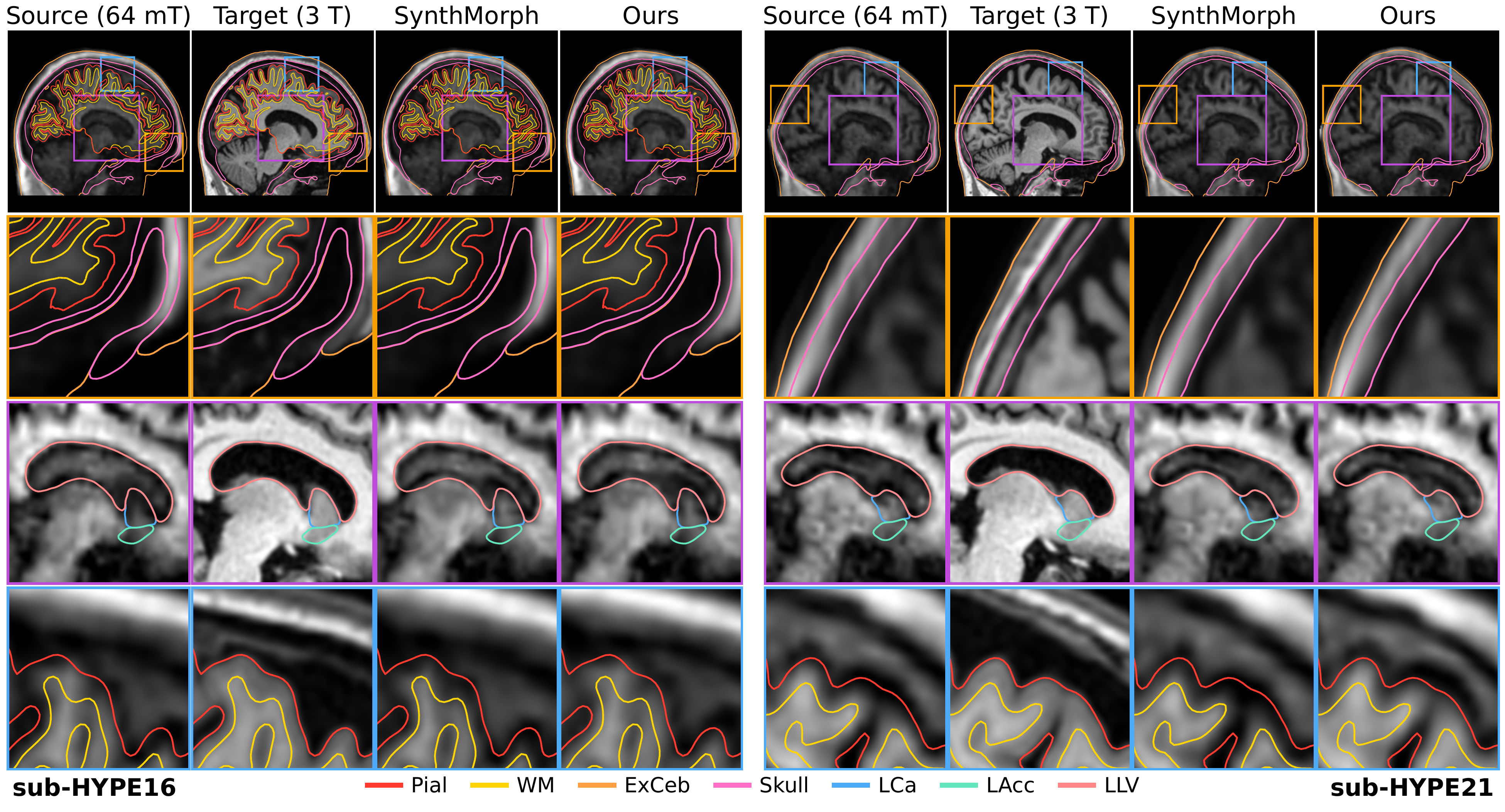}
    \caption{\textbf{Qualitative comparison on KCL-HYPE (64\,mT $\rightarrow$ 3\,T).} Near-central sagittal slices of the two subjects with the largest extracerebral tissue and skull Dice gains relative to SynthMorph. Identical 3\,T target contours are overlaid across panels. Close-ups highlight scalp and skull (orange), periventricular structures (purple), and cortex (blue), with local contrast adjustment in the latter two. WM: white matter; ExCeb: extracerebral tissue; Ca: caudate; Acc: accumbens; LV: lateral ventricle (L: left; right-sided counterparts for sub-HYPE16).}
    \label{fig:vizs}
\end{figure}

Fig.~\ref{fig:vizs} illustrates improved agreement with HF scalp and skull contours using our method, while maintaining comparable cortical and subcortical alignment. These examples reinforce our quantitative findings, highlighting the particular benefit of incorporating the distortion prior in peripheral regions.

\section{Conclusion and Future Work}

We introduced an empirically grounded probabilistic model of GDs in LF MRI, enabling fast simulation and dense correspondence supervision through synthetic training pairs. Our experiments demonstrate improved peripheral alignment across independent HF--LF cohorts while maintaining substantially smoother transformations than pretrained SynthMorph. Solid-harmonic expansions offer one avenue for extending our rotationally invariant prior to geometry-specific angular patterns. Future work will also leverage our simulator to separate acquisition-induced deformations from biological changes in longitudinal MRI, where distortion can confound estimates of disease progression. Beyond longitudinal analysis, accounting for geometric variability across scanners is critical for LF segmentation and quantitative morphometry, as even accurately delineated structures may yield biased anatomical measurements.

Ultimately, our framework provides a foundation for extending the clinical utility of portable LF MRI beyond diagnosis to reliable quantitative assessment and disease monitoring at the point of care and in resource-limited settings.

\bibliographystyle{unsrt}
\bibliography{references}
\end{document}